\documentclass[sigconf,screen,authorversion,nonacm]{acmart}

\AtBeginDocument{%
  }

\usepackage{booktabs}
\usepackage{amsmath}
\makeatletter
\@ifpackageloaded{newtxmath}{}{\usepackage{amsfonts}}
\makeatother
\usepackage{bm}
\usepackage{array}
\usepackage{textcomp}
\usepackage{verbatim}
\usepackage{arydshln}
\usepackage{xcolor,colortbl}

\newcommand{\papertitle}{Grid Optimization Foundational Models with Multi-Task Pre-Training}

\newcommand{\im}{\mathbf{j}}

\newcommand{\EDGES}{\mathcal{E}} % edges (lines + transformers)

\newcommand{\LOADS}{\mathcal{L}}
\newcommand{\GENERATORS}{\mathcal{G}}
\newcommand{\NODES}{\mathcal{N}}
\newcommand{\SG}{S^{\text{g}}} % complex generation
\newcommand{\SD}{S^{\text{d}}} % complex demand
\newcommand{\V}{\mathbf{V}}  % complex voltage
\newcommand{\VM}{\mathbf{v}} % voltage magnitude
\newcommand{\VA}{\bm{\theta}} % voltage angle
\newcommand{\SF}{S^{\text{f}}} % complex flow
\newcommand{\conj}[1]{{#1}^{*}}                  % complex conjugate
\newcommand{\diag}{\mathrm{diag}}
\newcommand{\Yff}{Y^{\text{ff}}}                 % = \gff + \im \bff
\newcommand{\Yft}{Y^{\text{ft}}}                 % = \gft + \im \bft
\newcommand{\Ytf}{Y^{\text{tf}}}                 % = \gtf + \im \btf
\newcommand{\Ytt}{Y^{\text{tt}}}                 % = \gtt + \im \btt
\newcommand{\YB}{Y}                              % branch admittance matrix
\newcommand{\YSER}{Y^{\text{se}}}                % series admittance
\newcommand{\YSHF}{Y^{\text{sh,f}}}              % from-end shunt
\newcommand{\YSHT}{Y^{\text{sh,t}}}              % to-end shunt
\newcommand{\YS}{Y^{\text{s}}}                   % bus shunt, = \GS + \im \BS
\newcommand{\ST}{S^{\text{t}}}                   % complex flow, to-end
\newcommand{\SMAX}{\overline{S}}                 % branch rating (rate_a)
\newcommand{\TD}{\mathbf{t}^{\text{d}}}          % load scaling factor
\newcommand{\TDmin}{\underline{\mathbf{t}^{\text{d}}_j}}
\newcommand{\TDmax}{\overline{\mathbf{t}^{\text{d}}_j}}
\newcommand{\XI}{\bm{\xi}}                       % thermal-limit slack
\newcommand{\DS}{\bm{\eta}}                      % complex bus power imbalance
\newcommand{\BOX}{\mathcal{B}}

\usepackage{tikz}
\usetikzlibrary{arrows.meta,positioning,calc,fit,backgrounds,shapes.geometric,decorations.pathreplacing}

\providecommand{\Description}[2][]{\ignorespaces}

\usepackage{newfloat}
\DeclareFloatingEnvironment[fileext=lop,placement={!t},name=Model]{model}
\makeatletter
\@ifclassloaded{acmart}{%
  \AtBeginEnvironment{model}{\let\@vspace\@vspace@orig\let\@vspacer\@vspacer@orig}%
  \AtBeginEnvironment{model*}{\let\@vspace\@vspace@orig\let\@vspacer\@vspacer@orig}%
}{}
\makeatother

\begin{document}

\title{\papertitle}

\author{Michael Klamkin}
\correspondingauthor
\email{klam@isye.gatech.edu}
\affiliation{%
  \institution{Georgia Institute of Technology}
  \city{Atlanta}
  \state{Georgia}
  \country{USA}
}
\affiliation{%
  \institution{Google DeepMind}
  \city{London}
  \country{United Kingdom}
}

\author{Eric Perim}
\author{Christoffel Doorman}
\author{Kyri Baker}
\author{Miha Zgubi\v{c}}
\author{Steven Bohez}
\author{Azzeddine Chenine}
\author{Yuan Chen}
\author{Sofia Liguori}
\affiliation{%
  \institution{Google DeepMind}
  \city{London}
  \country{United Kingdom}
}

\author{\c{C}a\u{g}lar \"{U}nl\"{u}}
\author{Sophie Elster}
\author{Sims Witherspoon}
\author{Andreas Fidjeland}
\author{Anna Koivuniemi}
\author{Peter Battaglia}
\author{Marc Peter Deisenroth}
\author{Luis Piloto}
\affiliation{%
  \institution{Google DeepMind}
  \city{London}
  \country{United Kingdom}
}

\renewcommand{\shortauthors}{Klamkin et al.}

\bibliographystyle{deps/ACM-Reference-Format}

\begin{abstract}
Recent research on neural grid optimization has received considerable attention due to the promise of producing solutions of reasonable accuracy at orders-of-magnitude speedup compared to classical methods. The vast majority of prior work in this field considers the classical Optimal Power Flow formulation, though Transmission System Operators (TSOs) have to solve many other optimization problems when planning and operating the grid. This paper explores using multi-task learning techniques to train a foundational grid optimization model. Unlike prior work that attempts to achieve topology generalization, we instead focus on solving multiple different problems while specializing to the topology, operational capabilities, and responsibilities of a particular TSO. We argue that this multi-task-single-operator setting is both more aligned with real-world deployment constraints and results in better performance: results on small and large test cases show that models simultaneously pre-trained on three distinct optimization tasks achieve positive transfer, outperforming equivalent single-task models.
\end{abstract}

\makeatletter\maketitle\makeatother

\section{Introduction}

\begin{figure*}[!t]
    \centering
    \input{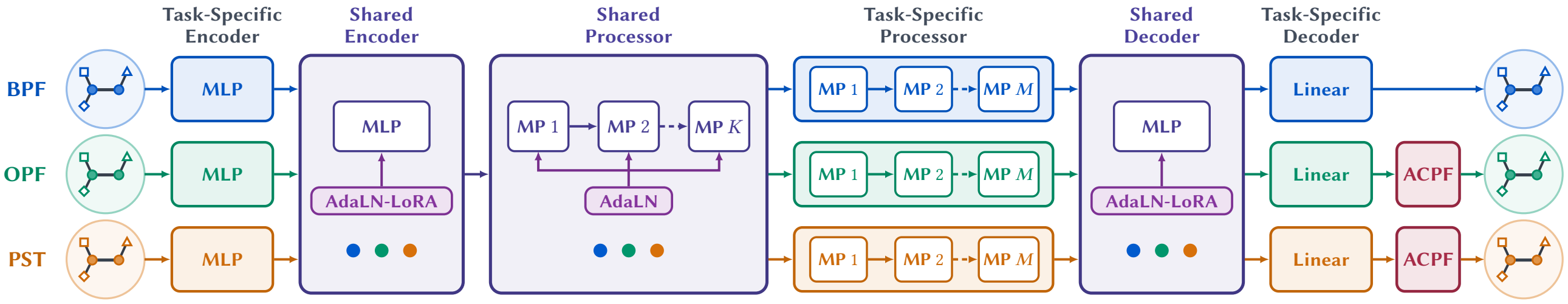}
    \caption{Multi-Task Neural Grid Optimization graph neural network architecture: task-specific outer encoder and decoder, shared encoder and decoder with AdaLN-LoRA adaptation, a shared processor with AdaLN followed by a task-specific processor, and for the OPF and PST tasks an AC Power Flow (ACPF) layer to guarantee power balance satisfaction. Described in Section~\ref{sec:arch}.}
    \Description{Multi-Task Neural Grid Optimization graph neural network architecture.}
    \label{fig:archoverview}
\end{figure*}

Data-driven grid optimization methodologies have received considerable attention from the power systems computation community recently, motivated mainly by 1) increased stochasticity on both sides of the meter, requiring Transmission System Operators (TSOs) to consider more scenarios in planning studies and 2) increased optimization complexity when incorporating the control of modern grid-enhancing technologies, such as phase-shifting transformers (PSTs), into classical optimization pipelines \cite{stover2022just, bugaje2023real,riskaware,opfreview,pst,zgubivc2026neural}. Each of these conditions represents a marked increase in the computational cost associated with planning and operating the grid, with approaches based on classical optimization methods now struggling to produce solutions within operationally relevant time constraints. Often, this forces operators to adopt approximate problem formulations, leading to fundamental feasibility and optimality gaps. Learning-based approaches, on the other hand, promise to alleviate this burden by shifting much of the computational cost offline and accepting a marginal accuracy decrease, in return producing reasonable solutions with orders of magnitude increase in throughput, while addressing the exact AC problem formulation.

However, existing research on learning-based approaches \cite{fioretto2020predicting,zamzam2020learning,pan2023deepopf,park2023self,opfreview,bas} has focused overwhelmingly on addressing one formulation at a time, typically solving for dispatch in Optimal Power Flow (OPF) \cite{molzahn2019survey}, and some recent work has begun to consider how to design foundational grid optimization models \cite{gridsfm, genco}. We argue that although training a single foundational model for all TSOs to share is an interesting idea, in reality each TSO has different infrastructure, market structures, and regulations to abide by, meaning a foundational model trained on an academic OPF formulation is unlikely to be directly applicable in practice. Furthermore, TSOs have diverse planning and operations responsibilities that require solving many different formulations besides OPF, e.g. reducing congestion using PSTs~\cite{pst, Verboomen}. 
Finally, data sovereignty policies complicate training cross-operator models on real-world data as operators are often prevented from sharing data \cite{ferc2016ceii,eu2017sogl,eu2024nccs}.

To better align with real-world operational constraints, this manuscript proposes a multi-task-single-operator learning framework for training foundational neural grid optimization models. The framework trains one model \textit{per operator}, improving its accuracy by learning from all tasks simultaneously in the pre-training phase. As detailed in Section \ref{sec:arch}, the framework combines graph neural networks (GNNs)~\cite{owerko2020optimal,falconer2023leveraging,canos,battaglia2018relational} with adaptive layer normalization (AdaLN)~\cite{adaln} and low-rank adaptations (LoRA)~\cite{lora}, producing an architecture that can specialize to a particular operator's system characteristics and leverage a shared physics-grounded task-conditioned latent space. Results across three different grids show that sharing parameters in this way unlocks \textit{positive transfer} \cite{caruana1997multitask,multitask, standley2020which} -- a model pre-trained on multiple tasks outperforms equivalent models trained on a single task, using the same datasets, base architectures, and total training step budget.

\section{Multi-Task Neural Grid Optimization}

This section describes the per-task dataset generation, the GNN architecture (illustrated in Figure \ref{fig:archoverview}), and the training algorithm for the Multi-Task Neural Grid Optimization (MT-NGO) framework.

\subsection{Each Formulation is a Task}

In MT-NGO, tasks are optimization formulations. We consider three tasks in this paper, all using the AC power flow physics model: bounded power flow (BPF), phase-shifting transformer optimization (PST), and optimal power flow (OPF). Note that the framework is formulation-agnostic; it is easy to add other tasks such as unit commitment or optimal line switching, based on the TSO's needs.

Model~\ref{model:acopf} states the base optimal power flow (OPF) formulation considered in this work, following GOC3 \cite{goc3,holzer2024go}; the objective function \eqref{model:acopf:obj} maximizes the value of served load minus the cost of generation and constraint violations, \eqref{model:acopf:kirchhoff} and \eqref{model:acopf:ohm} enforce Kirchhoff's current law and Ohm's law, \eqref{model:acopf:thrmbound} imposes thermal limits of monitored branches $\EDGES^\text{m}$, \eqref{model:acopf:slackbus} sets the reference voltage angle, and \eqref{model:acopf:box} represents bounds on generation, voltage, and violation slack variables; note this includes generator ramping limits.

We introduce the relevant notations next, starting from the AC branch model used in this work. A branch (transmission line or transformer) $e$ is described by the admittance matrix $\YB_{e}\in\mathbb{C}^{2\times2}$:
\begin{align*}
    \YB_e = \begin{bmatrix}
        \Yff_e & \Yft_e \\
        \Ytf_e & \Ytt_e
    \end{bmatrix} = \begin{bmatrix}
      \dfrac{\YSER_{e}}{|T_{e}|^{2}} + \YSHF_{e} & -\dfrac{\YSER_{e}}{\conj{T_{e}}}\\[6pt]
      -\dfrac{\YSER_{e}}{T_{e}} & \YSER_{e} + \YSHT_{e}
    \end{bmatrix}
\end{align*}
where $\YSER_e$ is the series admittance, $\YSHF_e$, $\YSHT_e$ are the shunt admittances at the from- and to- ends,  and $T_e=\tau_e \exp({\im \varphi_e})$ is the complex tap ratio ($T_e=1$ for lines). Writing $\V_{e} = (\V_{f}, \V_{t})$ for the voltage phasors at the two ends of $e$, with $\V_{f} = \VM_{f} \exp({\im \VA_{f}})$, the current is $\YB_{e} \V_{e}$ and the flows at each end are $  \begin{bmatrix} \SF_{e}; \ST_{e} \end{bmatrix} = \diag(\V_{e}) \conj{\big(\YB_{e} \V_{e}\big)}.$ We denote by $\SD_j$ the nominal demand and by $\TD_j \in [\TDmin, \TDmax]$ the fraction served, $\DS_i \in \mathbb{C}$ is the power balance slack penalized by $\sigma^{\text{p}}$ and $ \sigma^{\text{q}}$, and $\XI_e \geq 0$ is the thermal overload penalized by $\sigma$. $\GENERATORS_i, \LOADS_i, \EDGES_i, \EDGES^R_i$ denote the sets of generators, loads, and from-/to-end branches incident to bus $i$, respectively; $\mathcal{N}$ is the set of buses (nodes) and $\mathcal{E}$ the set of branches (lines and transformers, or edges). $u_j$ and $c_j$ denote load utilities and generator costs, $\YS_i$ the shunt admittance, and $\SMAX_e$ the thermal rating.

The phase-shifting transformer problem (PST)~\cite{Verboomen,pst} is the congestion-management counterpart of Model~\ref{model:acopf}: $\varphi_{e}$ become discrete decision variables $\varphi_{e} \in \Phi_e$ entering constraint \eqref{model:acopf:ohm} through $T_e$. Load dispatch is frozen at its nominal value, $\Re \SG_{j}$ is fixed for non-slack generators, and the bounds on $\VM_{i}$ are tightened to $\pm 5\%$ of their dispatch value. Note that, with these modifications, the objective reduces to only the constraint violation terms. We replicate the formulation and PST placements used in CANOS-PST \cite{pst}.

Similarly, the bounded power flow (BPF) task omits thermal limits \eqref{model:acopf:thrmbound} and fixes load dispatch, $\Re \SG_j$ at non-slack generators and $\VM_i$ at regulated (PV/slack) buses. Thus, BPF reduces to minimizing imbalance subject to bounds on $\Im\SG_j$ at PV and $\VM_i$ at PQ buses.

\begin{model}[!t]
  \begin{subequations}
      \begin{align}
          \max_{\substack{{\SG, \SF, \ST,}\\ \V, \TD, \XI, \DS}} \;\;
            & \textstyle\sum_{j \in \LOADS} u_j\big(\TD_j \Re\SD_j\big)
              - \textstyle\sum_{j \in \GENERATORS} c_j\big(\Re \SG_j\big)
              \notag \\[-13pt]
            & \quad
              - \textstyle\sum_{e \in \EDGES^{\text{m}}} \sigma \XI_e
              - \textstyle\sum_{i \in \NODES}
                \big( \sigma^{\text{p}} |\Re \DS_i| + \sigma^{\text{q}} |\Im \DS_i| \big)
            \label{model:acopf:obj} \\[2pt]
          \text{s.t.} \;\;
          & \textstyle\sum_{j\in\GENERATORS_i} \SG_j
            - \textstyle\sum_{j\in\LOADS_i} \TD_j \SD_j
            - \conj{\YS_i} \VM_i^2 + \DS_i
            \notag \\
          & \quad= {\textstyle\sum_{e \in \EDGES_{i}}\!\SF_{e}
            + \textstyle\sum_{e \in \EDGES^R_{i}}\!\ST_{e},
            \; \forall i \in \NODES}
            \label{model:acopf:kirchhoff} \\
          & \big[\SF_{e}, \ST_{e}\big]^{\!\top}
            = \diag(\V_e) \conj{\big(\YB_e \V_e\big)}
            , \;\forall e \in \EDGES
            \label{model:acopf:ohm} \\
          & \max\big\{|\SF_{e}|, |\ST_{e}|\big\} \leq \SMAX_{e} + \XI_{e}
            , \;\forall e \in \EDGES^{\text{m}}
            \label{model:acopf:thrmbound} \\
          & \VA_{\text{ref}} = 0
            \label{model:acopf:slackbus} \\[-3pt]
          & \big( \SG, \VM, \TD, \XI \big) \in \BOX
            \label{model:acopf:box}
      \end{align}
  \end{subequations}
  \caption{AC Optimal Power Flow}
  \label{model:acopf}
\end{model}

\subsection{Unique Input Distributions per Task}

A particularly important practical consideration is that different tasks are used in different situations. BPF and OPF may be used for real-time dispatch or when simulating markets over a long time period, while PST would be used only in situations where congestion reduction while maintaining already-fixed dispatches is necessary. Thus the OPF dataset should cover a wide range of conditions while the PST dataset should focus on the congested regime. Unlike prior work \cite{pglearn, genco} which match operating points across tasks, we purposely vary the input distribution per task, to match how the sub-models are used in practice. We generate OPF and BPF samples by scaling loads by a global factor $s\sim\mathcal{U}(0.8,1.2)$, distributed across loads via a symmetric Dirichlet split with $\pm5\%$ noise; cost curves are rescaled accordingly.
For PST, the CANOS-PST procedure is used to create a dataset of congested instances~\cite[Appendix C]{pst}. Each task's dataset has 30,000 samples, split 90/5/5 at random to create the training, validation, and test sets. Multi-task training alternates between each task's dataset (see Section \ref{sec:algo}).

\subsection{Multi-Task Neural Network Architecture}\label{sec:arch}

We build upon the CANOS \cite{canos} architecture, an encode-process-decode heterogeneous graph neural network architecture~\cite{battaglia2018relational}. For each type of node and edge, the network first uses a task-specific 2-layer MLP encoder to project the raw features to a shared latent dimension $h$, then a shared MLP encoder to further process the features. Next, the graph undergoes $L_{\text{proc}}$ steps of learned message passing. The output of the message passing is then forwarded first to a shared latent decoder MLP and finally to node/edge type-specific linear decoders to produce the decision variable predictions. Predictions that are bounded pass through a final layer to guarantee the output satisfies the domain constraints. We enforce box bounds in $\BOX$ with a scaled and shifted sigmoid. Note that, to stabilize learning, we optionally add a soft voltage angle bound not present in $\BOX$, enforced using $\overline{\VA}\times\operatorname{tanh}(\VA/\overline{\VA})$. For BPF, regulated bus voltage magnitudes $\VM_i$ are pinned to their setpoints and, for PST, phase shifts $\varphi_e$ are relaxed continuously during training, and during evaluation are rounded to the nearest discrete tap in $\Phi_e$~\cite{pst}.

To generalize CANOS to the multi-task setting, we first note that CANOS' outer encoders (resp. decoders) are inherently task-specific since different formulations will have different numbers of input features per node or edge type (resp. output features). For instance, in OPF $\Re\SG$ is an output feature while in PST it is an input feature. Thus, we use task-specific outer encoders and decoders, and share inner parameters. We propose to share both the inner encoder and decoder as well as the majority of the processor message-passing steps, as visualized in Figure \ref{fig:archoverview}. The task-specific processor, together with the task conditioning described next, controls cross-task interference during pre-training, allowing for positive transfer.

For shared layers, MT-NGO implements a custom task-based conditioning inspired by FiLM \cite{film}, AdaLN \cite{adaln}, and LoRA \cite{lora}. Specifically, every linear layer of shared MLPs is conditioned using a pre-linear adaptive LayerNorm (AdaLN) \cite{adaln} and optionally augmented by low-rank adaptation (LoRA) \cite{lora}. Given an input activation $x \in \mathbb{R}^{d_{\text{in}}}$ and a shared linear layer with weight $W \in \mathbb{R}^{d_{\text{out}} \times d_{\text{in}}}$ and bias $b \in \mathbb{R}^{d_{\text{out}}}$, we first apply LayerNorm, $\operatorname{LN}(x)$, followed by per-task affine modulation centered at the identity:
\begin{equation}\label{eq:adaln_mod}
    \tilde{x}_\tau = (1 + \gamma_\tau) \odot \operatorname{LN}(x) + \beta_\tau, \qquad \gamma_\tau, \beta_\tau \in \mathbb{R}^{d_{\text{in}}}.
\end{equation}
Note that we apply the AdaLN transformation before every linear layer within each shared MLP, rather than only once per sub-block input as in DiT~\cite{adaln}. For MLPs in the shared encoder and decoder, this modulated $\tilde{x}_\tau$ is further augmented by injecting per-task 
LoRA matrices $A_\tau \in \mathbb{R}^{r \times d_{\text{in}}}, B_\tau \in \mathbb{R}^{d_{\text{out}} \times r}$:
\begin{equation}\label{eq:adalndlor}
\begin{aligned}
    y = \sigma\big((W
     + \frac{\alpha}{r} B_\tau A_\tau) \tilde{x}_\tau + b \big),
\end{aligned}
\end{equation}
where $\sigma$ is the activation function, $r \in \mathbb{N}$ is the LoRA rank, and $\alpha \in \mathbb{R}_+$ a scaling factor. Similar to AdaLN-Zero and LoRA~\cite{adaln,lora}, we initialize $\gamma_\tau, \beta_\tau, B_\tau$ for identity adaptation, i.e. the adapted layer matches the shared base layer $W\operatorname{LN}(x) + b$ at initialization.

For the OPF and PST tasks, a differentiable Newton-Raphson (NR) AC Power Flow layer~\cite{tinney1967power,donti2021dc3,blondel2022efficient} is used to guarantee satisfaction of the power balance constraints \eqref{model:acopf:kirchhoff}. Furthermore, an outer loop is used to reduce $\Im\SG_j$ bound violations via PV-PQ switching~\cite{zhao2008pvpq,murray2015robust}. We implement a custom NR layer in JAX which performs symbolic analysis offline to achieve high throughput during inference. Due to this layer, the OPF and PST predictions satisfy active and reactive power balance as well as reactive generation limits at PV buses. We warm-start NR using raw predictions and during training use IFT \cite{blondel2022efficient} to differentiate through it. When warm-started NR fails to converge during training, the layer acts as an identity function. Similar to \citet{pst} we include an auxiliary loss term to minimize the distance between the pre- and post-power flow solutions. If the layer fails to converge during evaluation, or converges to a root with voltages outside $[0.5, 1.5]$ p.u., we re-solve from flat start; this procedure achieves over 99.9\% convergence across all models on the test set.
Note that, unlike BPF, the NR layer cannot enforce bound constraints at all buses / generators; residual bound violations can still arise either at the slack bus or when newly switched buses themselves induce violations. Since NR outputs are not clamped to bounds, the OPF and PST losses include additional terms beyond \eqref{model:acopf:obj} to penalize any residual bound violations.

\subsection{Multi-Task Training Algorithm}\label{sec:algo}

\begin{table*}[!t]
    \centering
    {\small
    \setlength{\tabcolsep}{3pt}
    \setlength{\extrarowheight}{1pt}
    \setlength{\aboverulesep}{0pt}\setlength{\belowrulesep}{0pt}
    \begin{tabular}{l|l|c;{2pt/2pt}cc|c;{2pt/2pt}cc|c;{2pt/2pt}cc}
        \toprule
        & & \multicolumn{3}{c|}{37-bus} & \multicolumn{3}{c|}{617-bus} & \multicolumn{3}{c}{1576-bus} \\
        Task & Metric & \multicolumn{1}{c}{Ipopt} & NGO & \textbf{MT-FT} & \multicolumn{1}{c}{Ipopt} & NGO & \textbf{MT-FT} & \multicolumn{1}{c}{Ipopt} & NGO & \textbf{MT-FT} \\
        \midrule
        BPF & $|\Re\DS|_{\max}$ ($10^{-1}\text{ p.u.}$, $\downarrow$) & 0 & 0.8{\tiny$\pm$0.1} & \textbf{0.4}{\tiny$\pm$0.1} & 0 & 11.4{\tiny$\pm$0.9} & 10.8{\tiny$\pm$1.1} & 0 & 87.0{\tiny$\pm$8.0} & \textbf{62.9}{\tiny$\pm$1.5} \\
         & $|\Re\DS|_{\text{mean}}$ ($10^{-2}\text{ p.u.}$, $\downarrow$) & 0 & 1.3{\tiny$\pm$0.1} & \textbf{0.8}{\tiny$\pm$0.1} & 0 & 6.7{\tiny$\pm$0.5} & \textbf{6.0}{\tiny$\pm$0.4} & 0 & 16.5{\tiny$\pm$0.2} & \textbf{14.9}{\tiny$\pm$0.2} \\
         & $|\Im\DS|_{\max}$ ($10^{-1}\text{ p.u.}$, $\downarrow$) & 0 & 0.46{\tiny$\pm$0.02} & \textbf{0.27}{\tiny$\pm$0.01} & 0 & 6.8{\tiny$\pm$0.4} & 7.1{\tiny$\pm$0.2} & 0 & 83.1{\tiny$\pm$1.7} & \textbf{73.0}{\tiny$\pm$1.5} \\
         & $|\Im\DS|_{\text{mean}}$ ($10^{-2}\text{ p.u.}$, $\downarrow$) & 0 & 0.90{\tiny$\pm$0.03} & \textbf{0.58}{\tiny$\pm$0.02} & 0 & 3.7{\tiny$\pm$0.2} & \textbf{3.4}{\tiny$\pm$0.2} & 0 & 18.4{\tiny$\pm$0.3} & \textbf{14.8}{\tiny$\pm$0.3} \\
        \cdashline{2-11}[2pt/2pt]
         & \#Params (M, task / shared) & --- & 8.37 & 2.24 / 7.30 & --- & 8.99 & 2.44 / 7.20 & --- & 12.03 & 2.78 / 10.96 \\
         & Runtime, test set ($\text{s}$, $\downarrow$) & 27.4 & 0.2{\tiny$\pm$0.0} & 0.2{\tiny$\pm$0.0} & 3{,}562 & 2.8{\tiny$\pm$0.1} & 3.3{\tiny$\pm$0.2} & 15{,}068 & 11.5{\tiny$\pm$0.8} & 12.6{\tiny$\pm$1.1} \\
        \midrule
        OPF & $V_{\max}$ ($10^{-3}\text{ p.u.}$, $\downarrow$) & 0 & 0 & 0.00{\tiny$\pm$0.01} & 0 & 0.02{\tiny$\pm$0.02} & 0.01{\tiny$\pm$0.03} & 0 & 0 & 0.01{\tiny$\pm$0.02} \\
         & $V_{\text{mean}}$ ($10^{-5}\text{ p.u.}$, $\downarrow$) & 0 & 0.0{\tiny$\pm$0.02} & 0.0{\tiny$\pm$0.04} & 0 & 0 & 0.0{\tiny$\pm$0.06} & 0 & 0 & 0.0{\tiny$\pm$0.01} \\
         & $Q^{\text{g}}_{\max}$ ($10^{-3}\text{ p.u.}$, $\downarrow$) & 0 & 0 & 0 & 0 & 2.3{\tiny$\pm$4.5} & 2.3{\tiny$\pm$1.7} & 0 & 0 & 0 \\
         & $Q^{\text{g}}_{\text{mean}}$ ($10^{-4}\text{ p.u.}$, $\downarrow$) & 0 & 0 & 0 & 0 & 0.8{\tiny$\pm$1.5} & 0.8{\tiny$\pm$0.6} & 0 & 0 & 0 \\
         & $P^{\text{slack}}_{\max}$ ($10^{-1}\text{ p.u.}$, $\downarrow$) & 0 & 0.12{\tiny$\pm$0.01} & \textbf{0.05}{\tiny$\pm$0.01} & 0 & 1.4{\tiny$\pm$1.0} & \textbf{0.7}{\tiny$\pm$0.1} & 0 & \textbf{42.4}{\tiny$\pm$0.3} & 42.7{\tiny$\pm$0.2} \\
         & Overload $\sum\XI$ ($10^{-2}\text{ p.u.}$, $\downarrow$) & 0 & 0 & 0 & 0 & 0 & 0 & 0.3 & 1.9{\tiny$\pm$1.0} & \textbf{1.0}{\tiny$\pm$0.2} \\
         & Penalized Obj. ($\text{k\$/h}$, $\uparrow$) & 98.1 & 94.2{\tiny$\pm$0.2} & \textbf{95.9}{\tiny$\pm$0.2} & 1{,}142 & 1{,}033{\tiny$\pm$76} & \textbf{1{,}087}{\tiny$\pm$5} & 2{,}462 & 2{,}129{\tiny$\pm$30} & \textbf{2{,}166}{\tiny$\pm$16} \\
        \cdashline{2-11}[2pt/2pt]
         & Conv. ($\%$, $\uparrow$) & 89.8 & 100.0{\tiny$\pm$0.0} & 100.0{\tiny$\pm$0.0} & 89.5 & 100.0{\tiny$\pm$0.0} & 100.0{\tiny$\pm$0.0} & 99.17 & 99.98{\tiny$\pm$0.05} & 99.99{\tiny$\pm$0.02} \\
         & \#Params (M, task / shared) & --- & 8.38 & 2.26 / 7.30 & --- & 9.01 & 2.46 / 7.20 & --- & 12.04 & 2.79 / 10.96 \\
         & Runtime, test set ($\text{s}$, $\downarrow$) & 71.3 & 7{\tiny$\pm$2.5} & 8{\tiny$\pm$2.1} & 1{,}898 & 3{\tiny$\pm$0.1} & 5{\tiny$\pm$0.3} & 68{,}030 & 14{\tiny$\pm$1} & 15{\tiny$\pm$3.7} \\
        \midrule
        PST & $V_{\max}$ ($10^{-3}\text{ p.u.}$, $\downarrow$) & 0 & 5.0{\tiny$\pm$0.3} & \textbf{3.9}{\tiny$\pm$0.3} & 0 & 0.3{\tiny$\pm$0.1} & 0.3{\tiny$\pm$0.1} & 0 & 1.3{\tiny$\pm$0.5} & 7.4{\tiny$\pm$9.7} \\
         & $V_{\text{mean}}$ ($10^{-5}\text{ p.u.}$, $\downarrow$) & 0 / 0.1 & 16.3{\tiny$\pm$1.0} & \textbf{12.0}{\tiny$\pm$1.1} & 0 & 0.1{\tiny$\pm$0.03} & 0.1{\tiny$\pm$0.03} & 0.7 / 1.0 & 0.6{\tiny$\pm$1.4} & 3.2{\tiny$\pm$4.9} \\
         & Overload $\sum\XI$ ($10^{-1}\text{ p.u.}$, $\downarrow$) & 6.72 / 9.55 & 6.79{\tiny$\pm$0.02} & \textbf{6.77}{\tiny$\pm$0.01} & 30.4 / 36.5 & 33.7{\tiny$\pm$0.2} & \textbf{32.5}{\tiny$\pm$0.2} & 116.9 / 157.6 & 149.5{\tiny$\pm$59.6} & \textbf{126.4}{\tiny$\pm$4.4} \\
         & Max Line Load ($\%$, $\downarrow$) & 129.20 / 136.47 & 128.31{\tiny$\pm$0.03} & 128.31{\tiny$\pm$0.03} & 134.3 / 138.6 & 136.0{\tiny$\pm$0.1} & \textbf{134.9}{\tiny$\pm$0.1} & 143.3 / 149.3 & 148.6{\tiny$\pm$11.4} & \textbf{144.3}{\tiny$\pm$0.9} \\
         \cdashline{2-11}[2pt/2pt]
         & Conv. ($\%$, $\uparrow$) & 99.7 / 97.9 & 100.0{\tiny$\pm$0.0} & 100.0{\tiny$\pm$0.0} & 99.9 / 98.4 & 100.0{\tiny$\pm$0.0} & 100.0{\tiny$\pm$0.0} & 64.84 / 74.82 & 99.99{\tiny$\pm$0.04} & 100.00{\tiny$\pm$0.0} \\
         & \#Params (M, task / shared) & --- & 8.38 & 2.25 / 7.30 & --- & 9.01 & 2.46 / 7.20 & --- & 12.04 & 2.79 / 10.96 \\
         & Runtime, test set ($\text{s}$, $\downarrow$) & 135.3 / 66.0 & 7{\tiny$\pm$0.3} & 7{\tiny$\pm$0.2} & 1{,}992 / 1{,}032 & 4.6{\tiny$\pm$1.2} & 6{\tiny$\pm$2.2} & 8{,}566 / 5{,}046 & 19{\tiny$\pm$1.6} & 18{\tiny$\pm$1.3} \\
        \bottomrule
    \end{tabular}
    }
    \caption{Aggregated results averaged across ten seeds on held-out test sets comparing single-task NGO and per-task fine-tuned MT-FT. Ipopt for PST shows both RelaxRound / Fixed-PST \cite{pst}. Bold indicates a statistically significant difference.}
    \label{tab:results}
\end{table*}

Multi-task training is implemented using an unsupervised~\cite{donti2021dc3,park2023self,chen2024end} primal-dual~\cite{ldf,selfcertifying} approach, similar to that of CANOS-PST \cite{pst}. Constraint violations $v$ within each constraint group $I$ are aggregated using power mean $\mathcal{M}_{p_{\text{agg}}}(v) = \big(\frac{1}{|I|}\sum_{i\in I}|v_i|^{p_{\text{agg}}}\big)^{1/p_{\text{agg}}}$. For BPF, bus power imbalances are penalized using $p_{\text{agg}}=1.25$. For OPF and PST, generator and branch thermal limits use mean aggregation ($p_{\text{agg}}=1$) while post-powerflow bus voltage bounds are treated using the shifted-power penalty Lagrangian Dual Framework (LDF) \cite{ldf} approach from CANOS-PST~\cite{pst}; we add only a cap of $0.1$ p.u. after which the penalty switches to linear to prevent blowup. Note that we use separate dual multipliers for each task. Each multi-task training step uses a single-task batch, alternating from step to step ($\text{BPF} \rightarrow \text{OPF} \rightarrow \text{PST}$). To stabilize the learning dynamics, we use a per-leaf\footnote{Here ``leaf'' refers to a parameter tensor, i.e. a single weight matrix or bias vector.} Schedule-Free AdamW \cite{schedulefree}. Inactive task-specific leaves are masked on each step so their moments, weight decay, and Schedule-Free averages advance only on steps for their task. For shared parameters, we maintain per-task second-moment estimates and scale updates by a factor $\eta_{\text{shared}}$, with optional update-RMS clipping~\cite{adafactor}. Following the multi-task pre-training, we fine-tune the task-active subset of an independent copy of the multi-task model per task, e.g. we remove the BPF- and OPF-specific parameters for PST fine-tuning. Besides specializing per-task, the two-stage training also allows for fine-tuning stage-specific hyperparameters, as detailed in appendix Table~\ref{tab:configs}.

\section{Experimental Results}\label{sec:results}

To assess the efficacy of MT-NGO, we compare fine-tuned multi-task pretrained models (MT-FT) with ordinary neural grid optimization models (NGO), holding fixed the total number of training steps, the datasets, and the base architectures. In particular, we optimize the base hyperparameters using validation metrics via Vizier \cite{golovin2017google} to maximize single-task training performance, to isolate the benefit of multi-task pre-training and fine-tuning. Thus, hyperparameters used only by multi-task were tuned with base settings fixed; we expect further performance improvements when co-optimizing these. We run training for 360,000 total steps, with MT-FT pre-training for the first 180,000 then fine-tuning for 60,000 steps per task. Full hyperparameter settings are in the appendix (Table \ref{tab:configs}). 

All results are reported as means and standard deviations across ten runs, differing only in the seeds controlling the data shuffling and weight initializations. For each run, we select the best checkpoint using the mean rank across metrics on the validation set. Results are presented on held-out test samples. As classical baselines for BPF and OPF, we use a direct application of Ipopt \cite{ipopt}; for PST we replicate the \citet{pst} Fixed-PST and RelaxRound baselines. Convergence rates are shown in the ``Conv.'' rows of Table~\ref{tab:results}; for NGO and MT-FT this refers to the AC Power Flow (ACPF) layer. We repeat this procedure on three datasets based on the GOC3 37-bus, 617-bus, and 1576-bus\footnote{For $1576$-bus, we contract lines with $r=0$ and transformers with ($|x|\leq10^{-4}$) to avoid ill-conditioned branch admittances; $37$- and $617$-bus have neither.} instances \cite{goc3,holzer2024go}. 

The ``\#Params'' rows in Table~\ref{tab:results} show the number of parameters per model per task; the three single-task 37-bus NGO models combined have 25.14M parameters while the three-task MT model has 14.05M parameters. Thus, the pre-training stage has 44-46\% fewer parameters compared to the three single-task models, saving memory for the bulk of training, while adding only 7-14\% in the fine-tuning stage. The ``Runtime'' rows in Table~\ref{tab:results} compare the time each method needs to solve the test set; NGO and MT-FT are orders of magnitude faster than single-threaded Ipopt. All training and timing measurements ran on a single NVIDIA A100-40GB GPU.

Across all three grids, MT-FT is significantly better than single-task NGO on 23 metrics and significantly worse on only one; Table \ref{tab:results} aggregates the results, using the two-sided Mann-Whitney $U$ test ($p<0.05$) to assess significance. On BPF, MT-FT reduces active and reactive power imbalance metrics by 35-47\% on 37-bus and reduces mean imbalances by 9-11\% on 617-bus. On 1576-bus BPF, MT-FT significantly reduces all four metrics by 10-28\%. On 37-bus OPF, MT-FT achieves 56\% lower active slack violation resulting in an average objective improvement of 1.8k\$/h. On 617-bus OPF, MT-FT matches NGO bound violations while halving the active slack violations. At the same time, MT-FT improves both the average objective value, by 54k\$/h, and its cross-seed stability, shrinking the standard deviation by 93\%. On 1576-bus OPF, MT-FT trades a 1\% increase in active slack violations for 66\% lower total overload and a 48k\$/h objective improvement. Finally on PST, MT-FT matches or outperforms NGO across all metrics on all grids except for voltage bounds on 1576-bus, though it consistently achieves lower total overload on this case, on average 15\% lower with $13\times$ lower standard deviation.

\section{Conclusion}

This paper presented a multi-task learning framework for neural grid optimization. Under matched architectures, datasets, and step budgets, the multi-task models improve residuals in BPF, objectives in OPF, and congestion in PST across grids spanning tens to thousands of buses. 
The framework can be extended to other grid optimization tasks based on each TSO's needs.
We argue that, although it requires careful treatment in the training algorithm and architecture design, sharing parameters across tasks rather than across operators/grid topologies is simultaneously more aligned with practical constraints around data privacy and improves results.
Finally, while we suspect task similarity drives most of the positive transfer, more research is needed to disentangle its effect from other features, e.g. combining datasets or fine-tuning.

% \clearpage
\bibliography{deps/refs}
\appendix
\begin{table*}[t]
    \centering
    {\fontsize{8pt}{10pt}\selectfont
    \begin{tabular}{llccc}
        \toprule
        Category & Hyperparameter & 37-bus & {617-bus} & 1576-bus \\
        \midrule
        Base Arch. & Latent dimension $h$ & 128 & 128 & 128 \\
        (All Tasks) & Task-specific encoder & Nonlinear (2) & Nonlinear (2) & Nonlinear (2) \\
         & Inner encoder hidden layers $L_{\text{enc}}$ & 2 & 2 & 3 \\
         & Message-passing steps $L_{\text{proc}}$ & 9 & 11 & 12 \\
         & Inner decoder $(h_{\text{dec}}, L_{\text{dec}})$ & $(256, 1)$ & $(64, 2)$ & $(256, 3)$ \\
         & Task-specific decoder & Linear (1) & Linear (1) & Linear (1) \\
         & Soft voltage-angle bound $\overline{\VA}$ (rad) & 1.0 & 1.5 (BPF only) & --- \\
        \midrule
         Optimizer & Peak learning rate & $1.88\times 10^{-4}$ & $2.31\times 10^{-4}$ & $4.37\times 10^{-4}$ \\
         & Batch size & 20 & 12 & 5 \\
         & LR warmup steps & 2{,}000 & 11{,}575 & 16{,}539 \\
         & Schedule-Free AdamW $\beta_1$ & 0.934 & 0.909 & 0.916 \\
         & Weight decay & 0.0813 & 0.0170 & 0.0067 \\
         & Max gradient norm & 2.00 & 2.00 & 1.96 \\
        \midrule
        BPF Task & Bus power imbalance ($p_{\text{agg}}$, weight) & $(1.25, 1.0)$ & $(1.25, 1.0)$ & $(1.25, 1.0)$ \\
        \midrule
        {OPF Task} & {Economic objective loss weight} & {$10^{-7}$} & {$10^{-7}$} & {$10^{-7}$} \\
         & {Generator bound (agg., weight)} & {mean, 1.0} & {mean, 1.0} & {mean, 1.0} \\
        \midrule
        OPF \& PST & Max NR steps ($Q^{\text{g}}$ limits) & 10 (All-At-Once) & 10 (All-At-Once) & 10 (All-At-Once) \\
         & NR warm-start weight ($w_0\to w_{\text{end}}$) & $1.0\to 0.1$ & $1.0\to 0.1$ & $1.0\to 0.1$ \\
         & NR warm-start decay steps & 30{,}657 & 18{,}000 & 57{,}972 \\
         & Voltage bound aggregation $p_{\text{agg}}$ & 11.25 & 8.60 & 13.43 \\
         & Voltage bound penalty $p_{\text{pen}}$ & 31.75 & 14.69 & 24.94 \\
         & LDF initial multiplier $\lambda_0$ & 0.019 & 1.000 & 1.000 \\
         & LDF max multiplier $\lambda_{\max}$ & 44.65 & 12.17 & 1.50 \\
         & LDF dual learning rate $\text{lr}_{\lambda}$ & 0.026 & 0.080 & 0.029 \\
         & LDF start step & 77{,}025 & 53{,}634 & 108{,}816 \\
         & LDF update period $k$ (steps) & 660 & 718 & 399 \\
         & LDF constraint tolerance & 0.006 & 0.006 & 0.006 \\
         & {Thermal limit (agg., weight)} & {mean, 7.81} & {mean, 14.70} & {mean, 18.80} \\
        \midrule
        Adaptation & Shared processor steps & 8 / 9 & 9 / 11 & 11 / 12 \\
        (MT only) & LoRA rank $r$ / scaling $\alpha$ (enc./dec.) & 64 / 128 & (32,64)/(64,128) & (32,64)/(32,64) \\
        \midrule
        Optimizer & Shared leaf update scale & {1.00} & 0.80 & 0.82 \\
        (MT only) & Update RMS clipping threshold & Off & 2.0 & 2.0 \\
        \midrule
        {Stage-2 FT} & {Optimizer state restoration} & {Reset} & {Reset} & {BPF: $\nu$ only, OPF: Reset, PST: Continue} \\
        (MT only) & {$\eta_{\text{shared}}$ / RMS clip} & {1.00 / Off} & {0.80 / 2.0 (BPF: 1.0 / Off)} & {1.0 / Off (PST: 0.65 / Off)} \\
         & {BPF peak LR / warmup} & {$0.1\times$ / 1{,}500} & {$1.5\times$ / 1{,}500} & {$1.8\times$ / 4{,}000} \\
         & {BPF LR schedule / $\beta_1$ / $p_{\text{agg}}$ / WD} & {Constant / --- / --- / ---} & {Constant / --- / --- / ---} & {Cosine / 0.97 / 1.15 / ---} \\
         & {OPF peak LR / warmup} & {$0.15\times$ / 1{,}500} & {$1.0\times$ / 11{,}575} & {$0.4\times$ / 1{,}500} (gen. wt. 2.0) \\
         & {OPF LDF $\lambda$ / NR weight} & {Keep / $0.1{\to}0.1$} & {Reset $\lambda_0$ / $1.0{\to}0.1$} & {Keep ($\lambda_{\max}{=}30.74$) / $0.1{\to}0.1$} \\
         & {PST peak LR / warmup} & {$1.5\times$ / 1{,}500} (thrm. wt. 62.49) & {$1.0\times$ / 11{,}575} & {$1.5\times$ / Continue} \\
         & {PST LDF $\lambda$ / NR weight} & {Keep / Constant (0.1)} & {Reset $\lambda_0$ / $1.0{\to}0.1$} & {Keep ($k{=}5$) / Constant (0.1)} \\
        \bottomrule
    \end{tabular}}
    \caption{Hyperparameter configurations used for Table~\ref{tab:results}. Categories marked ``(MT only)'' apply only to multi-task models.}
    \label{tab:configs}
\end{table*}

\end{document}